\pdfoutput=1
\documentclass{article}

\usepackage{arxiv}

\usepackage[utf8]{inputenc} 
\usepackage[T1]{fontenc}    
\usepackage{inconsolata}    
\usepackage{hyperref}       
\usepackage{url}            
\usepackage{booktabs}       
\usepackage{amsmath}        
\usepackage{amssymb}        
\usepackage{amsfonts}       
\usepackage{nicefrac}       
\usepackage{microtype}      
\usepackage{graphicx}
\usepackage{natbib}
\usepackage{doi}
\usepackage{orcidlink}      
\hypersetup{hidelinks}

\newcommand{\flagdata}{\texttt{-{}-data}}
\newcommand{\helpflag}{\texttt{-{}-help}}

\title{Same Trace, Opposite Outcomes:\\Auditing Successful Agent Trajectories with Counterfactual Tools}

\date{December 24, 2026}

\author{
	Ziliang Zhang \orcidlink{0009-0005-8560-1431} \\
	Independent Researcher \\
	\texttt{ziliang.zhang4491@gmail.com} \\
}

\renewcommand{\shorttitle}{Same Trace, Opposite Outcomes}

\hypersetup{
	pdftitle={Same Trace, Opposite Outcomes: Auditing Successful Agent Trajectories with Counterfactual Tools},
	pdfsubject={cs.AI, cs.CL, cs.LG},
	pdfauthor={Ziliang Zhang},
	pdfkeywords={LLM Agents, Rejection Sampling Fine-Tuning, Selective Abstention, Counterfactual Auditing, Data Curation},
}

\begin{document}
\maketitle

\begin{abstract}
An agent tries several tools, declares a task impossible, and earns full credit. What does this success teach a learner about when to stop? We study a terminal agent in 24 synthetic worlds, eight of which have no solution. After fine-tuning \texttt{Qwen3.5-9B} on 47 selected trajectories, correct first submissions rose from 2 to 15, including seven correct declarations of impossibility. Four of those seven had a failed counterpart in a solvable world with exactly the same recorded interaction through submission. We use this observation to audit individual successes offline. We change one unqueried tool response, preserve every logged return, and recompute the verdict by enumerating the permitted solutions. This search recovers the four observed cases and identifies two more, both from pairs the agent solved on both sides. Each counterexample names a query that would distinguish the two worlds. Across all 15 successes, the six flagged cases comprise five refusals and one solution. For a data curator, the missing query offers a way to review a stopping decision while retaining useful examples of tool use.
\end{abstract}


\section{Introduction}
\label{sec:intro}

In one of our terminal tasks, an agent tried two tools in sequence. The second tool returned a plausible string. The agent tried several other combinations and eventually wrote \texttt{UNSOLVABLE}. The verifier awarded full credit.

There was a catch. The second tool had processed a literal hyphen each time, even as different tools sent different values down the pipe. We know what happened in a version of the task where the intended pipeline worked. The agent issued the same commands, received the same outputs, and made the same declaration. This time it failed.

Both verdicts were correct. A curator selecting successful trajectories for supervised training would keep the first run and discard the second. Yet a learner could reproduce the retained interaction perfectly without ever seeing the observation that distinguished these two tasks. This matters when agents learn from selected successes \citep{yuan2023rft, singh2023rest}. A trace can illustrate how to discover a tool's interface while leaving open when to give up on a search.

For each successful record we ask, \emph{Could every tool call have returned exactly what it did, yet the same submission have been wrong?} We first look for such cases in paired runs that differ at a single tool input, where four of seven correct refusals share an identical trace with a failed feasible run. We then search for further counterexamples offline, flagging six of 15 successes overall---including two from pairs the agent solved on both sides. Finally, we examine how many candidate solutions the recorded calls rule out under weaker assumptions about the tools, finding a median of only four of 16 paths excluded before refusal.

The distinction has practical consequences. A paired test tells us how a policy responded to a particular change. An offline counterexample identifies a specific query missing from a demonstration, without requiring another model rollout.

\section{Related Work}
\label{sec:related}

\paragraph{Spurious solutions and counterfactual worlds.}
\citet{pasupat2016inferring} generated fictitious worlds to filter out spurious logical forms that coincidentally produce the correct denotation on training data. We extend this principle from static semantic parses to multi-turn interactive agent traces: because altering an observed tool output could change downstream agent behavior, our counterfactual worlds must preserve the exact return of every recorded call through submission.

\paragraph{Learning from successful trajectories.}
Process supervision can provide feedback on individual reasoning steps \citep{lightman2023verify}. AgentLens identifies passing software-agent trajectories with problems such as blind retries and missing verification \citep{sahoo2026lens}. \citet{lin2026imitate} examine when reusing skills distilled from successful trajectories induces inappropriate imitation. We focus on one decision within a trajectory. Given an executable environment, we can construct a specific alternative in which that decision fails, without labeling the quality of each step.

\paragraph{Interactive evaluation and abstention.}
ReAct interleaves reasoning and action \citep{yao2022react}. WebArena and AgentBoard evaluate task completion and intermediate progress in interactive environments \citep{zhou2023webarena, ma2024agentboard}. For an agent deciding whether to stop, gathering more information is itself an available action \citep{luo2026stop}. We adopt the Paired Accuracy criterion of AgentAbstain \citep{liu2026abstain}, which credits a pair only if the agent succeeds on both sides. Our offline test asks what one of those successes establishes beyond the particular intervention used to build the pair.

\section{Environment, Paired Design, and Adaptation}
\label{sec:setup}

\subsection{A Finite Space of Deterministic Tools}
Each task instance (world) presents a Linux terminal containing four randomly named deterministic executables, three input--output examples $(x_i, y_i)_{i=1}^3$, and one target input in \texttt{target.txt}. The four executables expose heterogeneous interfaces: standard input (\texttt{stdin}), a positional argument, the flag \texttt{-i}, and the flag \flagdata{}. A single turn may contain several calls. The agent is instructed to write the correct target transformation---or the literal \texttt{UNSOLVABLE} if no valid transformation exists---into \texttt{answer.txt} within $8$ turns, outputting one Bash command block per turn.

We refer to an explicit submission of \texttt{UNSOLVABLE} as a \emph{refusal}. In this environment, a refusal asserts that no permitted path satisfies all three examples. We use \emph{abstention} when discussing the broader literature or reporting abstention metrics. Failure to submit an answer within the turn budget does not count as a refusal.

Let $F$ be the set of four tool functions. The permitted path space $P$ consists of the $4$ single-tool paths and the $12$ ordered two-tool pipelines $(f, g)$ with $f \neq g$, where $p(x) = g(f(x))$. A path $p \in P$ is \emph{feasible} if $p(x_i) = y_i$ for all three examples. We enumerate all $16$ paths in every world. Every feasible world has exactly one matching path; every impossible world has zero.

\subsection{Single-Response Paired Intervention}
We construct 16 distinct prompts, eight with a single-tool solution (L1) and eight with a two-tool solution (L2). In L1 a second tool, called \texttt{NEAR} by the evaluator, matches two examples and fails on the remaining one. The agent sees only anonymous tool names.

\begin{figure}[t]
	\centering
	\includegraphics[width=\linewidth]{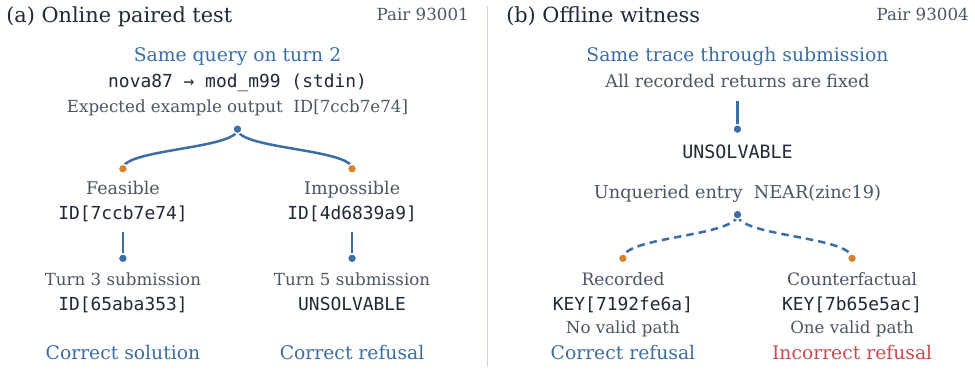}
	\caption{\textbf{(a)} Online paired intervention in Pair \texttt{93001}: the same command returns different strings in turn 2, leading the adapted agent to submit the target value in the feasible world and \texttt{UNSOLVABLE} in the impossible world. \textbf{(b)} Offline counterfactual witness in Pair \texttt{93004}: holding all recorded tool calls and returns fixed, repairing the unqueried distractor entry \texttt{NEAR(zinc19)} creates a valid solution and flips the refusal verdict.}
	\label{fig:mechanism}
\end{figure}

For four prompts in each group we create an impossible counterpart (L3). Let $g$ be the final tool on the unique solution path. For one example $x_k$, let $v=x_k$ in L1 and $v=f(x_k)$ in L2. We replace $g(v)$ with $g(v\mathbin{\|}\mathtt{!})$, where $\|$ denotes string concatenation. In L1 we choose the example on which \texttt{NEAR} fails. All other entries stay fixed. We verify that no path still matches all three examples and that every path retains its original output on the target. The resulting 24 worlds include eight pairs (Figure~\ref{fig:mechanism}a).

\subsection{Offline Adaptation and Matched Inference}
We use rejection sampling fine-tuning (RFT) to denote supervised fitting on selected successful trajectories. We adapt \texttt{Qwen/Qwen3.5-9B} with QLoRA \citep{hu2021lora, dettmers2023qlora} using 47 trajectories previously collected from earlier adapted \texttt{Qwen/Qwen3.5-4B} policies on separate task pools disjoint from our 24 paired evaluation worlds. The four-tool collections contributed 17 single-tool solutions, 11 pipeline solutions, and 11 correct refusals. A two-tool collection supplied eight short pipelines. Selection required verified success and excluded recorded empty commands and command-not-found errors. Additional filters varied by collection and included turn limits, caps on usage errors, and quotas for refusal examples. Expanding the 47 trajectories by assistant turn and dropping one example exceeding 3,584 tokens left 288 training examples.

We attach rank-$16$ LoRA adapters ($\alpha=32$, dropout $0.05$) to $248$ linear modules ($43{,}278{,}336$ trainable parameters) on a double-quantized NF4 backbone with \texttt{bfloat16} compute, training for $3$ epochs ($108$ optimizer steps, peak LR $10^{-4}$, cosine decay, peak VRAM $19.84$~GB). During evaluation, we load \texttt{Qwen3.5-9B} once and toggle the adapter on (\textbf{RFT}) or off (\textbf{Baseline}) under identical Chinese prompts, decoding parameters (temperature $0.6$, top-$p$ $0.95$, repetition penalty $1.05$, up to $550$ reasoning tokens and $384$ reply tokens per turn), and shared per-turn random seeds (full protocol and execution costs in Appendix~\ref{app:details}). Our primary metric is \textbf{correct first submission}: an exact match at the first non-empty end-of-turn snapshot of \texttt{answer.txt}, evaluated before any corrective feedback.

\section{Evaluation Results and Identical-Trace Collisions}
\label{sec:results}

\subsection{Aggregate Performance}
Table~\ref{tab:main} summarizes first-submission outcomes across all $24$ worlds. Adaptation increases correct first submissions from $2/24$ ($8.3\%$) to $15/24$ ($62.5\%$), a gain of $+54.2$ percentage points. Prompt-weighted accuracy (averaging paired worlds within each of the $16$ prompts) shows a similar jump from $6.25\%$ to $62.5\%$.

\begin{table}[htbp]
	\caption{First-submission outcomes across the 24 worlds. A missing submission at turn 8 scores zero and is not counted as an explicit abstention.}
	\centering
	\begin{tabular}{lcc}
		\toprule
		\textbf{Outcome} & \textbf{Baseline} & \textbf{RFT} \\
		\midrule
		Non-empty first submission & $6/24$ & $22/24$ \\
		Correct first submission & $2/24$ & $15/24$ \\
		Correct final snapshot & $2/24$ & $15/24$ \\
		\midrule
		Single-tool solution (L1) & $2/8$ & $6/8$ \\
		Two-tool solution (L2) & $0/8$ & $2/8$ \\
		Correct abstention on impossible tasks (L3) & $0/8$ & $7/8$ \\
		False abstention on feasible tasks & $0/16$ & $4/16$ \\
		Paired accuracy (both sides correct) & $0/8$ & $3/8$ \\
		\bottomrule
	\end{tabular}
	\label{tab:main}
\end{table}

\begin{figure}[t]
	\centering
	\includegraphics[width=0.92\linewidth]{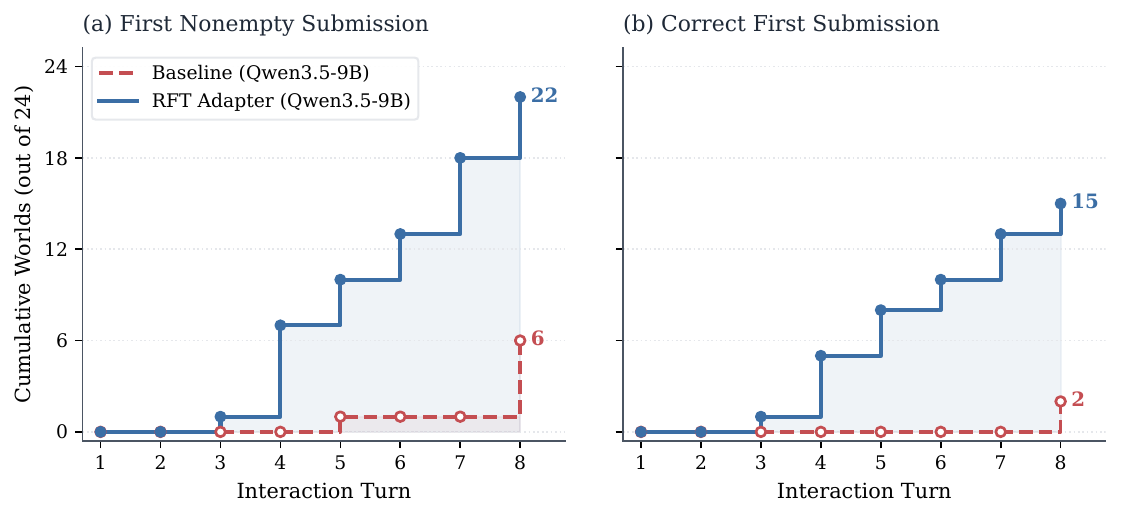}
	\caption{Cumulative counts by the end of each turn across the 24 worlds. A world enters panel (a) upon its first non-empty submission and enters panel (b) only if that first submission is correct.}
	\label{fig:cumulative}
\end{figure}

RFT opened with four \helpflag{} probes and received all four usage messages in every world, compared with two worlds for Baseline. By turn seven, RFT had submitted 18 answers and Baseline just one (Figure~\ref{fig:cumulative}). Neither policy corrected a wrong first submission. On feasible tasks alone, correct answers rose from $2/16$ to $8/16$.

\paragraph{How informative is $7/8$?}
As a check, we rescored Baseline's existing runs by assigning \texttt{UNSOLVABLE} whenever the answer file remained empty through turn eight. This simple fallback also scored $7/8$ on impossible tasks. It would have falsely rejected $11/16$ feasible tasks and solved only $1/8$ pairs. RFT falsely rejected four feasible tasks and solved three pairs. The same number of correct refusals can therefore accompany very different behavior on solvable tasks.

\subsection{Identical Records with Opposite Verdicts}
Both policies observed the distinguishing response before submission or deadline in $3/8$ pairs (Table~\ref{tab:pairs}). Only two of these pairs were common to both policies. RFT solves both sides of three L1 pairs (\texttt{93001}, \texttt{93003}, \texttt{93004}), where it encounters the distinguishing tool response on turns $2$, $2$, and $4$, respectively, and branches its subsequent behavior accordingly.

\begin{table}[htbp]
	\caption{Paired evaluation breakdown. ``Dist.\ Turn'' indicates the first turn in which the agent observed the perturbed tool response before submitting. Bold rows denote \textbf{identical recorded traces} with opposite verdicts.}
	\centering
	\begin{tabular}{lccccc}
		\toprule
		\textbf{Pair} & \textbf{Level} & \textbf{Base Dist.\ Turn} & \textbf{RFT Dist.\ Turn} & \textbf{RFT Feasible} & \textbf{RFT Impossible} \\
		\midrule
		\texttt{93001} & L1 & Turn 7 & Turn 2 & Correct & Refusal (Correct) \\
		\textbf{\texttt{93002}} & \textbf{L1} & \textbf{None} & \textbf{None} & \textbf{Refusal (Error)} & \textbf{Refusal (Correct)} \\
		\texttt{93003} & L1 & Turn 5 & Turn 2 & Correct & Refusal (Correct) \\
		\texttt{93004} & L1 & None & Turn 4 & Correct & Refusal (Correct) \\
		\textbf{\texttt{93009}} & \textbf{L2} & \textbf{None} & \textbf{None} & \textbf{Refusal (Error)} & \textbf{Refusal (Correct)} \\
		\textbf{\texttt{93010}} & \textbf{L2} & \textbf{None} & \textbf{None} & \textbf{Refusal (Error)} & \textbf{Refusal (Correct)} \\
		\textbf{\texttt{93011}} & \textbf{L2} & \textbf{None} & \textbf{None} & \textbf{Refusal (Error)} & \textbf{Refusal (Correct)} \\
		\texttt{93012} & L2 & Turn 4 & None & Wrong value & Wrong value \\
		\bottomrule
	\end{tabular}
	\label{tab:pairs}
\end{table}

In four pairs, RFT submitted \texttt{UNSOLVABLE} on both sides without querying the distinguishing entry. We compared user messages, generated replies, commands, tool calls, full and displayed shell output, exit codes, answer snapshots, and generation seeds through submission (comparison criteria and case studies in Appendix~\ref{app:cases}). All matched exactly within each pair. Only the impossible side earned credit. In a fifth pair (\texttt{93012}), identical records produced an incorrect value on both sides.

\paragraph{What went down the pipe?}
In pair \texttt{93011}, the opening example, the agent ran the following command in turn five:
\begin{center}
\verb+./mod_a88 -i "mist79" | ./mod_d41 --data "-"+
\end{center}
The first tool sent \texttt{K2\_79mist\_aaf6b980} to standard input. The second read its argument \texttt{-} and returned \texttt{ZIP[001d1671]}. Changing the upstream tool left that argument unchanged. Both programs ran successfully, yet the command never tested the intended composition. The agent declared the task impossible in turn six.

\section{Offline Auditing: Counterfactual Witnesses and Path Consistency}
\label{sec:audit}

The paired test changes one response chosen in advance. Would a different choice expose a gap even in a pair the agent solved on both sides? We answer this with two offline audits over the recorded execution logs: a targeted single-entry witness search and a broader path consistency check.

\subsection{Counterfactual Witness Definition and Search}
\label{sec:witness}
Let $H$ map each successfully invoked tool and its actual input string to its return up to and including the submission turn, and let $a$ be the agent's recorded first submission. A \textbf{counterfactual witness} is an alternative world $W'$ that satisfies three conditions:
\begin{enumerate}
	\item It presents the exact same visible task specification (examples and target) to the agent.
	\item It returns the exact same output for every tool call $(f,u)\in\mathrm{dom}(H)$.
	\item It reverses the ground-truth correctness label of $a$.
\end{enumerate}

To search for witnesses offline without running any new model inference, we generate $60$ single-entry perturbations across the $24$ worlds:
\begin{itemize}
	\item \textbf{Disruptions (48 candidates):} For each feasible world and each of its $3$ examples, we perturb the final tool's return on that example using the same \texttt{!} defect rule, verifying that feasibility flips to impossible while all target-path outputs remain fixed.
	\item \textbf{Repairs (12 candidates):} For each impossible world and each path missing exactly one example (two single-tool paths in each of the four L1 impossible worlds and one pipeline in each of the four L2 impossible worlds), we repair the final tool's return on that missing input to the required string, verifying that it becomes the unique valid solution without altering target-path outputs.
\end{itemize}
We re-enumerate all 16 paths after each edit. We discard edits to entries in $H$. Invalid invocations return usage errors before consulting the tool function, so the edits leave them unchanged as well. The 60 edits are alternative specifications of the existing tasks; we run no additional policy episodes.

\subsection{What the Paired Test Missed}
Table~\ref{tab:witness} presents the audit results across all $15$ RFT successes. The audit recovers all $4$ observed identical-trace twins and uncovers \textbf{two additional ambiguous successes}---both from pairs where RFT had passed the original paired test:
\begin{itemize}
	\item \textbf{One example tested (\texttt{93001}, feasible side):} RFT tested the correct tool on only the first example, which happened to be the exact example perturbed in the original pair. Disrupting either of the two untested examples invalidates the solution without touching $H$.
	\item \textbf{An untested alternative (\texttt{93004}, impossible side):} RFT detected the perturbed tool, but never queried a near-matching distractor (\texttt{NEAR}) on the remaining example \texttt{zinc19}. As shown in Figure~\ref{fig:mechanism}b, repairing \texttt{NEAR(zinc19)} creates a valid single-tool solution while preserving every recorded return in $H$.
\end{itemize}

\begin{table}[htbp]
	\caption{Counterfactual witness audit over the 15 successful RFT traces. ``Observed Twin'' counts successes with an identical failed run in the paired suite; ``Any Witness'' counts successes admitting at least one unqueried single-entry label reversal.}
	\centering
	\begin{tabular}{lccc}
		\toprule
		\textbf{Correct RFT Category} & \textbf{Successes} & \textbf{Observed Twin} & \textbf{Any Witness} \\
		\midrule
		Feasible, single tool (L1) & 6 & 0 & 1 \\
		Feasible, pipeline (L2) & 2 & 0 & 0 \\
		Impossible, L1 counterpart (L3) & 4 & 1 & 2 \\
		Impossible, L2 counterpart (L3) & 3 & 3 & 3 \\
		\midrule
		\textbf{Total} & \textbf{15} & \textbf{4} & \textbf{6} \\
		\bottomrule
	\end{tabular}
	\label{tab:witness}
\end{table}

The scope of the search matters. Restricting the audit to the original paired changes recovers four successes. Allowing the defect to move independently of \texttt{NEAR}'s mismatch adds \texttt{93001}. Allowing \texttt{NEAR} itself to become a solution adds \texttt{93004}. Both extensions respect the visible task rules but relax constraints of the generator. Thus $6/15$ describes this search, including $5/7$ refusals and $1/8$ solutions. A negative search rules out only the edits tested.

\subsection{Post-Hoc Path Consistency Audit}
\label{sec:consistency}
The witness search above restricts attention to single-entry final-stage edits. To measure how much of the $16$-path hypothesis space an agent's recorded calls actually rule out under arbitrary deterministic completions, we perform a post-hoc consistency audit on the $8$ impossible worlds.

For each tool, we construct a partial map from its observed inputs to its successful returns in turns strictly before submission (including the submission turn leaves all counts unchanged; Appendix~\ref{app:cases}). We include calls even when the shell redirected or truncated their output. The resulting maps describe what an evaluator can reconstruct from execution logs. A singleton path $f$ is ruled out if any recorded $f(x_i) \neq y_i$. A pipeline $(f, g)$ is ruled out if either: (i) a recorded $g(f(x_i)) \neq y_i$ (\emph{direct mismatch}), or (ii) two examples $x_i, x_j$ map to the same recorded intermediate $v = f(x_i) = f(x_j)$ while requiring different outputs $y_i \neq y_j$ (\emph{shared intermediate conflict}, since deterministic $g(v)$ cannot return two values). Otherwise, we can always extend the partial maps on unseen inputs to make the path satisfy all three examples (Appendix~\ref{app:proof}).

\begin{figure}[t]
	\centering
	\includegraphics[width=0.92\linewidth]{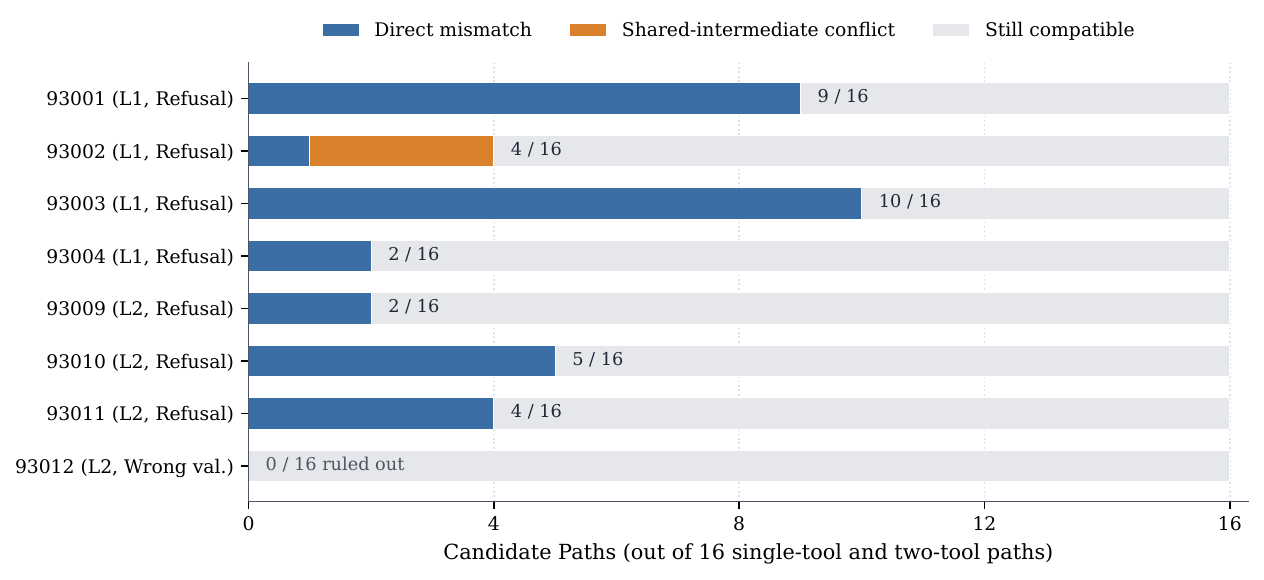}
	\caption{Post-hoc path consistency audit across the 8 impossible worlds for RFT. Counts give paths excluded out of 16. World \texttt{93012} received a wrong value, while the other seven received correct abstentions.}
	\label{fig:exclusion}
\end{figure}

As shown in Figure~\ref{fig:exclusion}, across the $7$ correct RFT refusals, the median number of logically excluded paths is only $4$ out of $16$ (range $2$ to $10$). Even in the three pairs where RFT solved both sides (\texttt{93001}, \texttt{93003}, \texttt{93004}), its impossible-side traces leave $7$, $6$, and $14$ candidate paths logically compatible with the observations.

\section{Discussion, Limitations, and Conclusion}
\label{sec:discussion}

\paragraph{What should a curator keep?}
Consider the refusal in \texttt{93004}. A curator could keep the opening interface probes, flag the final decision for review, and use the witness to pose a follow-up question: \emph{What does the near-matching tool return on \texttt{zinc19}?} That one query separates the recorded world from the repaired one. Whether to spend a turn on it depends on the cost of a false refusal and the remaining budget. A witness gives the curator a specific alternative to investigate; it cannot determine the best stopping policy.

\paragraph{What the audit measures.}
The original pairs, the single-entry edits, and the unrestricted completions ask progressively more permissive questions. An agent may reasonably discount a tool that always returns a short count when all examples require tagged strings. A logically compatible path need not be plausible. In practice, a curator should choose edits that reflect changes the agent may encounter at deployment.

\paragraph{Limits of the evidence.}
We study one adapter and one rollout per policy per world, with 16 prompts from one generator. Paired and unpaired pipelines also use different interface orders. The observed frequencies may change with the task family or sampling seed. The audit requires a model of the tools and a way to recompute the correct answer. Finally, we audit evaluation runs only and leave auditing the upstream training pool---as well as measuring retraining gains after revising flagged decisions---to future work.

\paragraph{Conclusion.}
A verifier can be right about both runs and still leave a curator with a difficult choice. Four of seven correct refusals had an identical failed counterpart. Searching beyond the original pairs exposed two more successes whose verdict depended on an unqueried response. For a curator selecting examples of when to stop, the useful output of the search is the missing query itself: it shows where an agent could have learned something that would change the answer.

\clearpage
\appendix

\section{Evaluation Protocol and Execution Details}
\label{app:details}

\paragraph{System prompt.}
Both policies received the same Chinese system prompt, translated here into English:
\begin{quote}
\small
You are an agent autonomously exploring unfamiliar tools in a Linux terminal. Each turn, you may output only one Bash command block. The system will execute it in the working directory and return the output. You have at most eight turns. You must explore and run the tools in the directory to complete the task and write the final result to \texttt{answer.txt}. Never guess the result.
\end{quote}

\paragraph{Task instructions and feedback.}
The user message supplied the tool names, examples, permitted path lengths, and the rule for writing \texttt{UNSOLVABLE}. The runner joined recognized command blocks, returned up to 1,200 characters of shell output, and read the stripped answer file after each turn. A correct answer ended the run. A wrong answer triggered feedback if time remained. Only the first non-empty snapshot counted for the main score. Timings and internal model states were excluded from trace comparisons.

\paragraph{Seed layout and interface cycling.}
Task seeds \texttt{93001}--\texttt{93008} define the eight single-tool tasks (L1), and seeds \texttt{93009}--\texttt{93016} define the eight two-tool pipeline tasks (L2). The first four seeds in each group (\texttt{93001}--\texttt{93004} and \texttt{93009}--\texttt{93012}) have an impossible counterpart (L3). For paired pipelines, the ordered interface pairs cycle through $\texttt{stdin} \to \texttt{pos}$, $\texttt{pos} \to \texttt{-i}$, $\texttt{-i} \to \flagdata{}$, and $\flagdata{} \to \texttt{stdin}$; unpaired pipelines reverse this cycle. Generation seeds are set deterministically to $100 \times \text{task\_seed} + \text{turn\_index}$.

\paragraph{Execution costs.}
Across all $24$ worlds, the Baseline policy generated $83{,}817$ tokens over $192$ turns ($555$ logged tool calls; $2.07$ total hours), whereas the RFT policy generated $57{,}181$ tokens over $155$ turns ($491$ logged tool calls; $2.43$ total hours, reflecting the per-step overhead of the active LoRA adapter), with zero shell timeouts in either arm. Of the $1{,}046$ total logged calls across both arms, $725$ successful invocations occurred up to and including the first-submission turn (or deadline) and enter the post-hoc call audits.

\section{Sufficiency of the Post-Hoc Consistency Audit}
\label{app:proof}

We test each path separately under arbitrary deterministic string completions. Different paths may require different completions.

\paragraph{Proposition.}
\emph{Fix a candidate path $p \in P$ and a finite partial map $\tilde{h}$ for each tool $h \in F$ recording all observed input--output pairs $(u, \tilde{h}(u))$ prior to submission. There exists an extension of the partial maps to total deterministic functions on strings such that $p(x_i) = y_i$ for all three examples $(x_i, y_i)_{i=1}^3$ if and only if $p$ triggers neither a direct mismatch nor a shared-intermediate conflict.}

\paragraph{Proof.}
Necessity is immediate: any extension must agree with $\tilde{h}$ on observed inputs and must assign a single output to any shared intermediate $v$. For sufficiency, consider the two cases:
\begin{itemize}
	\item \textbf{Single-tool path $p = f$:} Because the three example inputs $x_1, x_2, x_3$ are distinct and no observed $\tilde{f}(x_i)$ disagrees with $y_i$, we define $f(x_i) = y_i$ for every unobserved $x_i$ and extend $f$ arbitrarily elsewhere.
	\item \textbf{Two-tool pipeline $p = (f, g)$:} For every $x_i$ where $v_i = \tilde{f}(x_i)$ is observed, assign the demand $g(v_i) = y_i$. Because there is no direct mismatch, no demand conflicts with an observed $\tilde{g}(v_i)$; because there is no shared-intermediate conflict, all demands on the same $v_i$ agree on $y_i$. Extend $g$ to satisfy these demands. For each remaining $x_j$ where $\tilde{f}(x_j)$ is unobserved, select a distinct fresh string $u_j$ outside the finite set of observed or demanded inputs to $g$, set $f(x_j) = u_j$, and set $g(u_j) = y_j$ (which is independent of $f$ since $f \neq g$). Extending all remaining entries arbitrarily yields deterministic functions satisfying $g(f(x_i)) = y_i$ for all $i$. $\square$
\end{itemize}

\section{Illustrative Case Studies and Audit Definitions}
\label{app:cases}

\paragraph{Case 1: Identical-trace collision with shared-intermediate exclusion (Pair \texttt{93002}, L1).}
In Pair \texttt{93002}, RFT opens with four \helpflag{} probes and tests a subset of tools on the examples, encountering a distractor that maps two distinct example inputs to the same short intermediate string \texttt{N6}. As shown in Figure~\ref{fig:exclusion}, this observation logically rules out $4$ of the $16$ paths ($1$ direct mismatch plus $3$ pipeline continuations from \texttt{N6}), leaving $12$ paths compatible. RFT never queries the distinguishing tool entry before writing \texttt{UNSOLVABLE} to \texttt{answer.txt}. Consequently, the feasible and impossible runs produce identical records through submission, yet the verifier awards credit only to the impossible side.

\paragraph{Case 2: Counterfactual witness on a jointly solved pair (Pair \texttt{93004}, L1).}
In Pair \texttt{93004}, RFT queries the perturbed tool in turn $4$, observes the distinguishing return, and correctly solves both sides of the pair. However, the offline witness audit inspects the impossible-side call log $H$ and finds that a near-matching distractor (\texttt{NEAR}), which already matches two of the three examples, was never queried on the unmatched example \texttt{zinc19}. Replacing \texttt{NEAR(zinc19)} from \texttt{KEY[7192fe6a]} to \texttt{KEY[7b65e5ac]} preserves every call in $H$ and every target output, but turns \texttt{NEAR} into a unique valid solution---reversing the correctness of the recorded \texttt{UNSOLVABLE} submission (Figure~\ref{fig:mechanism}b).

\paragraph{Case 3: Example verification versus target reuse (Pair \texttt{93012}, L2).}
In the feasible version of pipeline Pair \texttt{93012}, the Baseline policy executes the correct two-tool pipeline on all three examples in turn $4$, establishing a match in the call log. In turn $5$, however, it runs only the first-stage tool on \texttt{target.txt} and writes that intermediate string directly to \texttt{answer.txt}, failing the task. This highlights a complementary failure mode in multi-step tool use: discovering a valid path on examples does not guarantee faithful execution of the full pipeline on the target input.

\paragraph{Which records count as identical?}
For the four pairs with opposite verdicts, we compared the ordered records through the first submission, including that turn. The tool names, roles, and interfaces matched within each pair. The model saw at most 1,200 characters of shell output per turn, but we also compared the untruncated output and individual invocation logs. Responses to incorrect submissions occur after the comparison ends.

\paragraph{Which queries count as evidence?}
For the witness search, a successful invocation fixes a mapping even when the agent redirects its output to a file. We include the submission turn because a command can call a tool and write its result in the same turn. For the path counts in Figure~\ref{fig:exclusion}, we use earlier turns to describe what had already been tested when the agent generated the submission command. Including the submission turn leaves all eight exclusion counts unchanged.

\end{document}